\documentclass{article}

\usepackage{PRIMEarxiv}
\usepackage[utf8]{inputenc}
\usepackage[T1]{fontenc}
\usepackage{amsmath,amssymb,amsfonts}
\usepackage{natbib}
\setcitestyle{authoryear,round,semicolon}
\usepackage{booktabs}
\usepackage{nicefrac}
\usepackage{microtype}
\usepackage{fancyhdr}
\usepackage{graphicx}
\usepackage{caption}
\usepackage{tabularx}
\usepackage{url}
\usepackage{hyperref}
\hypersetup{hidelinks}
\graphicspath{{media/}{Figures/}}
\title{Evaluating LLM Translation into First-Order Logic: Surface Similarity and Prover Accuracy}

\author{%
  Faith Sang\thanks{Faith Sang and Mina Gabriel contributed equally to this work.},\quad
  Mina Gabriel\textsuperscript{*},\quad
  Pei Wang\\[4pt]
  Department of Computer and Information Sciences\\
  Temple University, Philadelphia, PA, USA
}

\begin{document}
\maketitle
\thispagestyle{empty}
\begingroup
\renewcommand{\thefootnote}{}%
\footnotetext{Accepted at the NeSy-FM Workshop at AAAI 2027: Neuro-Symbolic AI in Large Foundation Models.}
\endgroup

\begin{abstract}
Neuro-symbolic reasoning systems use large language models (LLMs) to translate natural language into first-order logic (FOL) and automated theorem provers to reason over the generated formulas. The reliability of these systems depends on how accurately the generated formulas preserve the meaning of the original statements. However, it remains unclear whether commonly used evaluation metrics, such as surface similarity and prover accuracy, effectively measure translation quality. We evaluate eight open-weight LLMs on 203 FOLIO problems using Prover9. Our results show that BLEU-2 similarity between generated and reference formulas poorly predicts answer correctness (ROC-AUC of 0.45--0.64, where 0.50 represents chance). Six models achieve similar BLEU scores (0.521--0.545), yet their prover accuracy ranges from 66.5\% to 78.3\%. These findings remain consistent across different similarity measurements, prompts, random seeds, corrected FOLIO references, and 300 ProverQA problems. We also identify three limitations of prover accuracy: parsing choices can change accuracy by up to 11.8 percentage points, incorrect or inconsistent translations can produce correct answers, and benchmark annotation errors can distort model comparisons. In particular, reference-formula accuracy increases from 68.0\% on original FOLIO to 97.0\% on corrected FOLIO. Our findings demonstrate that neither surface similarity nor answer correctness alone guarantees faithful logical translation. We recommend complementing prover accuracy with answer-type accuracy, execution rates, premise consistency, documented parsing conventions, and corrected benchmark references.
\end{abstract}


\section{Introduction}

Neuro-symbolic reasoning systems use an LLM to translate natural-language premises and a conclusion into first-order logic (FOL). A symbolic prover then determines whether the conclusion follows from the premises \citep{pan2023logiclm,olausson2023linc}. The prover operates on the generated formulas, not the original text. Translation errors can therefore affect the final answer.

Translation quality is often measured by token overlap with reference formulas or exact match \citep{yang2024harnessing}. However, equivalent formulas can use different predicate names, such as \texttt{Cat(tom)} and \texttt{Feline(tom)}, if the names are used consistently. Conversely, similar formulas can have different meanings. For example, reversing the implication in $\forall x\,(\mathrm{Cat}(x)\rightarrow\mathrm{Animal}(x))$ gives $\forall x\,(\mathrm{Animal}(x)\rightarrow\mathrm{Cat}(x))$. The second formula no longer allows us to infer \texttt{Animal(tom)} from \texttt{Cat(tom)}.

Prover accuracy has a different limitation. In FOLIO \citep{han2022folio}, the answer is Uncertain when neither the conclusion nor its negation follows from the premises. An incorrect translation may also receive credit on an Uncertain problem if the prover fails to establish either the conclusion or its negation. Inconsistent premises can have the opposite effect, allowing the prover to establish both the conclusion and its negation.

We study two questions: how well does surface similarity predict correct prover answers, and what factors affect prover accuracy? Across eight LLMs and two benchmarks, we examine parsing rules, accidental correctness, reference errors, and translation failures associated with prompt design.

\section{Experimental Setup}

\paragraph{Datasets.} The FOLIO validation set \citep{han2022folio} contains 203 problems: 72 True, 62 False, and 69 Uncertain. Each includes natural-language premises, a conclusion, an answer label, and reference FOL formulas. The corrected release of \citet{fixingfolio2026} provides revised formulas and answers for 202 problems, with 17 changed labels. We also sample 300 ProverQA problems \citep{qi2025proverqa}, 100 per difficulty level, from the 1,443 of 1,458 problems whose reference formulas reproduce the expected answer under our checker (Appendix~E).

\paragraph{Models.} We evaluate eight open-weight models: Llama-3.1-8B and Llama-3.3-70B \citep{grattafiori2024llama3}, Qwen2.5-7B and Qwen2.5-72B \citep{qwen2025qwen25}, Qwen3-32B in non-thinking mode \citep{yang2025qwen3}, Gemma-3-27B \citep{gemma2025gemma3}, Mistral-Small-24B \citep{mistral2025small3}, and DeepSeek-V3 \citep{deepseek2024v3}.

\paragraph{Prompts and decoding.} P1 gives notation rules and five single-sentence examples from MALLS \citep{yang2024harnessing}, four with quantifiers. P2 gives notation rules that permit equality, requires explicit quantifier scope, and includes a complete argument with a ground conclusion (a conclusion without variables). Both prompts request entities, predicates, premise formulas, and a conclusion formula (Appendix~A). We use temperature 0.1, repetition penalty 1.15, and at most 1024 new tokens. The main experiment uses seed 42; robustness experiments also use seeds 43 and 44.

\paragraph{Parsing and theorem proving.} We implemented two parsers. The initial parser uses regular expressions to extract formulas and passes them to the checker unchanged. The uniform parser first normalizes formatting in model outputs and reference formulas. It extracts the first conclusion line, normalizes quotes and subscript digits, replaces square brackets with parentheses, removes trailing commentary outside balanced parentheses, and joins multi-word or quoted names (e.g., \texttt{Stable(Diamond Mine)} becomes \texttt{Stable(Diamond\_Mine)}). We manually audited all 16 commentary cuts and 305 identifier joins in the main FOLIO run. These normalization steps did not change any reference formula; reference accuracy remained 138/203. Unsupported constructs such as sets, ${<}$, $\in$, and $\bot$ remain Error and count as incorrect (Appendix~B).

The checker parses formulas into an abstract syntax tree using connective precedence ($\leftrightarrow\,<\,\rightarrow\,<\,\oplus\,<\,\vee\,<\,\wedge$) and compiles them to Prover9 syntax \citep{mccune2010prover9}. It converts identifiers to ASCII and adds prefixes to distinguish variables, constants, predicates, and functions. Exclusive disjunction $a\oplus b$ becomes $(a\wedge\neg b)\vee(\neg a\wedge b)$. The checker repairs unbalanced parentheses, found in roughly 30 original FOLIO references, by adding or removing parentheses until a formula parses. We use widest quantifier scope for original FOLIO and model outputs: $\forall x\,A(x)\rightarrow B(x)$ means $\forall x\,(A(x)\rightarrow B(x))$. Corrected references use narrow scope \citep{fixingfolio2026}. Following \citet{han2022folio}, the checker returns True if it proves the conclusion, False if it proves only its negation, and Uncertain if it proves neither. Each proof has a 10-second limit. If both proofs succeed, the checker records the premises as inconsistent.

\paragraph{Evaluation metrics.} We report prover accuracy, 95\% bootstrap confidence intervals (5,000 resamples), execution rate (the percentage of problems processed without errors), and accuracy by answer type (True, False, and Uncertain). We use BLEU-2 \citep{papineni2002bleu} to measure token overlap between generated and reference formulas for both conclusions and complete arguments. To reduce the influence of naming conventions, we split CamelCase and snake\_case identifiers into words or replace them with placeholders. ROC-AUC measures how well BLEU-2 distinguishes correct from incorrect prover answers, with 0.5 indicating chance-level discrimination. We use exact McNemar tests for paired accuracy comparisons and tie-adjusted Spearman $\rho$ for rank correlations.

\begin{table}[htbp]
\centering
\small
\setlength{\tabcolsep}{7pt}
\textbf{Panel A: Original FOLIO (203 problems)}\\[4pt]
\begin{tabular}{@{}lrrrrrrr@{}}
\toprule
FOL source & Acc. & 95\% CI & Exec. & True & False & Unc. & T+F \\
\midrule
Always ``Uncertain'' & 34.0 & -- & -- & 0/72 & 0/62 & 69/69 & 0.0 \\
Reference FOL & 68.0 & -- & 100.0 & 39/72 & 31/62 & 68/69 & 52.2 \\
Llama-3.1-8B & 45.3 & 38.4--52.2 & 91.1 & 29/72 & 11/62 & 52/69 & 29.9 \\
Qwen2.5-7B & 53.2 & 46.3--60.1 & 92.6 & 24/72 & 23/62 & 61/69 & 35.1 \\
Gemma-3-27B & 66.5 & 60.1--72.9 & 94.1 & 39/72 & 31/62 & 65/69 & 52.2 \\
Mistral-Small-24B & 70.9 & 64.5--77.3 & 98.5 & 46/72 & 36/62 & 62/69 & 61.2 \\
Llama-3.3-70B & 71.9 & 65.5--77.8 & 95.6 & 49/72 & 33/62 & 64/69 & 61.2 \\
Qwen3-32B & 72.9 & 66.5--78.8 & 97.5 & 48/72 & 37/62 & 63/69 & 63.4 \\
DeepSeek-V3 & 76.4 & 70.4--82.3 & 98.0 & 55/72 & 38/62 & 62/69 & 69.4 \\
Qwen2.5-72B & \textbf{78.3} & 72.4--83.7 & \textbf{99.5} & 53/72 & 43/62 & 63/69 & \textbf{71.6} \\
\bottomrule
\end{tabular}

\vspace{10pt}
\textbf{Panel B: Translation diagnostics and corrected FOLIO (202 problems)}\\[4pt]
\setlength{\tabcolsep}{8pt}
\begin{tabular}{@{}lrrrrrr@{}}
\toprule
FOL source & Quant. & BLEU-2 & AUC & Init. parser & Corr. Acc. & Corr. AUC \\
\midrule
Always ``Uncertain'' & -- & -- & -- & -- & 37.1 & -- \\
Reference FOL & -- & 1.00 & -- & 68.0 & 97.0 & -- \\
Llama-3.1-8B & 136 & 0.275 & 0.45 & 39.4 & 46.0 & 0.45 \\
Qwen2.5-7B & 11 & 0.472 & 0.59 & 51.7 & 56.9 & 0.64 \\
Gemma-3-27B & 1 & 0.530 & 0.64 & 61.1 & 69.8 & 0.64 \\
Mistral-Small-24B & 5 & 0.545 & 0.59 & 68.5 & 72.8 & 0.55 \\
Llama-3.3-70B & 21 & 0.521 & 0.53 & 60.1 & 75.2 & 0.57 \\
Qwen3-32B & 3 & 0.522 & 0.60 & 71.4 & 77.2 & 0.59 \\
DeepSeek-V3 & 8 & 0.523 & 0.60 & 74.9 & 78.7 & 0.62 \\
Qwen2.5-72B & 0 & 0.531 & 0.61 & 76.8 & \textbf{80.2} & 0.56 \\
\bottomrule
\end{tabular}
\caption{FOLIO validation, prompt P1, seed 42. Acc.: prover accuracy (\%). Exec.: execution rate (\%, no Error). T+F: accuracy on True and False problems. Quant.: number of 143 ground reference conclusions written with a quantifier. AUC: conclusion BLEU-2 discrimination of correct and incorrect answers. Init. parser: accuracy with our initial parser (no normalization). Corr.: results against corrected references \citep{fixingfolio2026}. All other results use the uniform parser.}
\label{tab:main}
\end{table}

\section{Results}

Table~\ref{tab:main} summarizes the main FOLIO experiment. Prover accuracy ranges from 45.3\% to 78.3\%, while execution rates range from 91.1\% to 99.5\%.

\begin{figure}[htbp]
\centering
\includegraphics[width=0.58\linewidth]{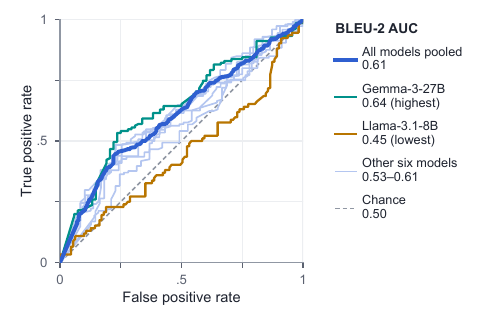}
\caption{ROC curves of conclusion BLEU-2 as a predictor of a correct prover answer (FOLIO, P1, seed 42; 203 problems per model). The thick line pools all eight models; Gemma-3-27B and Llama-3.1-8B have the highest and lowest per-model AUC. The dashed line indicates chance-level discrimination.}
\label{fig:bleu}
\end{figure}

\paragraph{Problem-level prediction.} Can BLEU predict whether a particular problem will be answered correctly? Conclusion BLEU-2 yields AUC values of 0.45--0.64 across models and 0.61 across all $8\times203$ translations (Figure~\ref{fig:bleu}). On True and False problems alone, AUC remains low (0.49--0.63). Scoring premises and conclusions together gives AUC 0.48--0.66 and model-level $\rho=0.43$ (0.14 without Llama-3.1-8B). Replacing identifier names with placeholders gives AUC 0.43--0.63. Identifier naming alone therefore does not explain the weak predictive performance.

\paragraph{Model-level comparison.} Does a model with higher average BLEU also have higher accuracy? Spearman correlation is $\rho=0.55$ across eight models and 0.32 without Llama-3.1-8B. The six models with at least 24B parameters have similar BLEU scores (0.521--0.545), but their accuracies differ by up to 11.8 percentage points (Table~\ref{tab:main}). Mistral-Small-24B has the highest BLEU (0.545), while Qwen2.5-72B has the highest accuracy (78.3\%) with lower BLEU (0.531).

\paragraph{Robustness across evaluation settings.} We repeat the FOLIO experiments with two prompts and three seeds (Table~\ref{tab:robust}). Accuracy standard deviations range from 0.3 to 3.0 percentage points, and model rankings agree across prompts ($\rho=0.90$). P2 improves Llama-3.3-70B (+5.6 points), Mistral-Small-24B (+4.8), Gemma-3-27B (+3.0), and Qwen2.5-7B (+2.5), but lowers Qwen2.5-72B ($-2.8$) and Llama-3.1-8B ($-1.6$). Despite these changes, BLEU AUC remains 0.44--0.64 across all 48 model, prompt, and seed combinations (median 0.57). Splitting identifier names into words gives the same median.

On corrected FOLIO, AUC remains 0.45--0.64, and model-level correlation is $\rho=0.04$ without Llama-3.1-8B. On ProverQA-300, accuracy ranges from 44.0\% to 89.7\% and generally decreases with difficulty: Qwen2.5-7B drops from 75\% to 50\%, and Gemma-3-27B from 83\% to 68\%. DeepSeek-V3 maintains 88--92\% accuracy and 100\% execution. Even with prover-verified references, BLEU AUC is only 0.47--0.57 (0.47--0.54 after splitting identifier names into words to reduce naming-format differences). Reference errors alone therefore cannot explain the weak prediction.

\begin{table}[htbp]
\centering
\small
\setlength{\tabcolsep}{6.5pt}
\begin{tabular}{@{}lcccccccc@{}}
\toprule
& \multicolumn{2}{c}{FOLIO (3 seeds)} & \multicolumn{6}{c}{ProverQA-300 (P1, seed 42)} \\
\cmidrule(lr){2-3} \cmidrule(lr){4-9}
Model & P1 & P2 & Acc. & Easy & Med. & Hard & Exec. & AUC \\
\midrule
Llama-3.1-8B & 40.2\,$\pm$\,1.7 & 38.6\,$\pm$\,0.3 & 44.0 & 51 & 45 & 36 & 87.7 & 0.55 \\
Qwen2.5-7B & 56.7\,$\pm$\,0.5 & 59.1\,$\pm$\,1.3 & 65.3 & 75 & 71 & 50 & 96.7 & 0.47 \\
Gemma-3-27B & 65.0\,$\pm$\,1.8 & 68.0\,$\pm$\,1.5 & 76.3 & 83 & 78 & 68 & 99.0 & 0.48 \\
Mistral-Small-24B & 71.4\,$\pm$\,1.3 & 76.2\,$\pm$\,0.8 & 81.7 & 85 & 83 & 77 & 99.7 & 0.55 \\
Llama-3.3-70B & 71.4\,$\pm$\,0.5 & 77.0\,$\pm$\,0.6 & 77.3 & 84 & 74 & 74 & 95.7 & 0.57 \\
Qwen3-32B & 72.9\,$\pm$\,3.0 & 74.2\,$\pm$\,1.2 & 80.0 & 87 & 79 & 74 & 97.7 & 0.55 \\
DeepSeek-V3 & 76.5\,$\pm$\,0.3 & \textbf{78.3}\,$\pm$\,2.0 & \textbf{89.7} & \textbf{92} & \textbf{88} & \textbf{89} & \textbf{100.0} & 0.55 \\
Qwen2.5-72B & \textbf{80.5}\,$\pm$\,1.9 & 77.7\,$\pm$\,0.3 & 85.7 & 90 & 87 & 80 & \textbf{100.0} & 0.55 \\
\bottomrule
\end{tabular}
\caption{FOLIO accuracy (mean $\pm$ sd over seeds 42--44) under prompts P1 and P2, and ProverQA-300 accuracy (overall and per difficulty level, \%), execution rate (\%), and conclusion BLEU-2 AUC. Llama-3.1-8B, Qwen2.5-7B, and Qwen3-32B are re-evaluated across all three seeds here, so their P1 means differ from the single-seed runs in Table~\ref{tab:main}.}
\label{tab:robust}
\end{table}

\section{Interpreting Prover Accuracy}

\paragraph{Parser sensitivity.} The uniform parser improves Llama-3.3-70B accuracy from 60.1\% to 71.9\%, recovering 24 correct answers without losing any ($p<10^{-6}$). Most gains come from normalizing names with spaces, such as \texttt{Stable(Diamond Mine)}. Llama-3.1-8B and Gemma-3-27B also improve significantly, by 5.9 and 5.4 percentage points; other gains are at most 2.4 points. With the initial parser, Llama-3.3-70B trails Qwen3-32B by 11.3 points. With the uniform parser, the gap is only 1.0 point. Thus, parser choices can affect model comparisons even when the generated formulas are unchanged.

\paragraph{Accidental correctness.} An incorrect translation may still be executable. If the prover cannot establish either the conclusion or its negation, it returns Uncertain, which may be the expected answer. Llama-3.1-8B answers 92 problems correctly, including 52 Uncertain problems. Its overall accuracy is 45.3\%, but accuracy on True and False problems is only 29.9\%. Always answering Uncertain gives 34.0\% overall accuracy. Among 42 correctly answered Uncertain problems with ground reference conclusions, the model introduces quantifiers in 39, suggesting possible accidental correctness. Another source of accidental correctness is inconsistent premises. Across eight models, both the conclusion and its negation are proved in 52 model-problem instances (3--9 per model). Of these, 19 receive credit as correct True answers because the checker prioritizes the positive proof.

\paragraph{Reference annotation errors.} Original FOLIO reference formulas achieve only 68.0\% accuracy under our checker. DeepSeek-V3 and Qwen2.5-72B appear to outperform them ($p=0.043$ and $p=0.010$). The corrected release \citep{fixingfolio2026} revises all 65 problems where the original formulas fail, including 11 with changed labels. Corrected reference accuracy reaches 97.0\% (196/202), significantly above every model ($p<10^{-8}$). The apparent model advantage disappears. Scope conventions also matter: applying widest scope to corrected references changes eight proved answers to Uncertain.

\section{Translation Error Analysis}

\paragraph{Fact-to-rule rewriting.} Llama-3.1-8B frequently translates individual facts into general logical rules, changing the meaning of the original statement. For example, the statement ``Mike has an F1 visa'' should be represented as \texttt{F1Visa(mike)}. Instead, the model generates \texttt{$\forall$x (InternationalStudent(x) $\wedge$ WantsToWorkInTheUS(x) $\wedge$ NeedsCPT(x)) $\rightarrow$ HasF1Visa(x)}, a general rule about international students that never mentions Mike. Under P1, the model introduces quantifiers in 136 of the 143 conclusions that contain no variables in their reference formulas. Across three repeated runs with different random seeds, this occurs in 122 to 128 conclusions. In contrast, Llama-3.3-70B exhibits this behavior in only 21 of 143 conclusions, the highest count among the remaining models. A similar pattern is observed on ProverQA, where Llama-3.1-8B exhibits this behavior in 207 of 300 problems, compared with 33 for Llama-3.3-70B and at most 6 for each remaining model. These results indicate that Llama-3.1-8B frequently struggles to preserve the distinction between individual facts and general rules.

To investigate whether this behavior is influenced by prompt design, we evaluate the same model using P2, which includes a complete logical argument with a ground conclusion. Unlike the single-sentence examples in P1, P2 shows a full argument whose conclusion is an individual fact written without quantifiers. This reduces the number of quantified conclusions from 122--128 under P1 to 26--32 under P2 across three random seeds. However, mean prover accuracy decreases slightly from 40.2\% to 38.6\%. These results suggest that prompt design can reduce specific translation errors without necessarily improving overall reasoning accuracy, as other translation errors may persist.

\paragraph{Qualitative and automatic error analysis.} Of 537 incorrect answers, automatic detectors identify 67 unparseable outputs across all models and 64 fact-to-rule cases among Llama-3.1-8B's 111 errors. They leave 314 errors unclassified (Appendix~D).
We inspected 50 initially incorrect outputs, sampling 6--7 per model. One error came from an earlier normalizer and was fixed, leaving 49 cases: incorrect logical structure (15), omitted premise content (7), incorrect references or ambiguous text (7), non-FOL output (6), inclusive instead of exclusive disjunction (5), inconsistent identifiers (4), missing commonsense assumptions (3), and fact-to-rule rewriting (2). Appendix~C provides examples. In the seven reference-error or ambiguity cases, the model agrees with the corrected answer or a defensible reading. The unparseability detector matches all six sampled cases (6/6), while the orphan-constant detector matches none of the five manually assigned causes it was compared against (0/5). Many sampled errors involve meaning rather than syntax.

Exclusive disjunction ($\oplus$, meaning either but not both) is another difficulty. Of 64 problems using $\oplus$ in the references, Qwen3-32B omits it in 60 and Llama-3.3-70B in 58, although P1 includes the operator. Five models have 13--33 points lower accuracy when omitting it: Mistral-Small-24B (83\% vs. 56\%), DeepSeek-V3 (80\% vs. 59\%), Qwen2.5-72B (88\% vs. 75\%), Gemma-3-27B (74\% vs. 60\%), and Qwen3-32B (100\%, $n=4$, vs. 67\%, $n=60$). Appendix~D gives all eight models. This association does not establish causation: neither Llama model shows a drop, difficulty may differ across problems, and \citet{fixingfolio2026} note that ``either--or'' is itself ambiguous in FOLIO.

\section{Related Work}

Logic-LM \citep{pan2023logiclm} and LINC \citep{olausson2023linc} combine LLM translation with symbolic reasoning and evaluate answer accuracy. Work on natural-language-to-FOL translation, including LogicLLaMA and MALLS \citep{yang2024harnessing}, also uses reference-based translation metrics. \citet{folmetrics2025} compare FOL similarity metrics with human judgments; we instead examine how surface similarity relates to prover accuracy. \citet{fixingfolio2026} correct annotation errors in FOLIO and MALLS. We study how these corrections change model evaluation.

\section{Conclusion}

Across eight LLMs and two benchmarks, BLEU is a weak predictor of correct prover answers, even when applied to full arguments or formulas with identifier names removed. Prover accuracy measures answer correctness, but depends on parsing rules, accidental correctness, premise consistency, and reference quality. We recommend reporting accuracy by answer type, an always-Uncertain baseline, execution and premise-consistency rates, parsing rules, and corrected reference results. A correct answer alone does not establish that the translation preserves the meaning of the original text.

\section{Limitations}
We test two prompts and three seeds at temperature 0.1 (one prompt and seed on ProverQA). One annotator labels the 50 sampled outputs. The disjunction analysis is correlational. The checker uses fixed scope conventions, a 10-second proof limit, and no unique-names assumption. Failure to prove a formula does not establish non-entailment. We evaluate BLEU-2 variants, not semantic-equivalence metrics.

\bibliographystyle{plainnat}
\bibliography{references}

\clearpage
\appendix
\setcounter{secnumdepth}{0}
\newcommand{\fol}[1]{\texttt{#1}}
\newenvironment{promptbox}{\par\smallskip\noindent\small\begin{list}{}{\leftmargin=1.0em\rightmargin=0.5em\itemsep=0pt\parsep=2pt}\item[]}{\end{list}\smallskip}

\section{Appendix A: Prompts}

Each prompt contains a system message and a user message. We replace \fol{<premise $i$>} and \fol{<conclusion>} with the numbered premises and conclusion of the input problem.

\paragraph{P1, system message.}
\begin{promptbox}
You are a logic expert. Translate natural language statements into first-order logic (FOL) rules.\par
FOL NOTATION RULES --- follow exactly:\par
1. You MUST USE these logical operators: $\oplus$ (either or), $\vee$ (disjunction), $\wedge$ (conjunction), $\rightarrow$ (implication), $\forall$ (universal), $\exists$ (existential), $\neg$ (negation), $\leftrightarrow$ (equivalence)\par
2. You MUST NEVER USE: =, !=, \%, bare variable expressions like ``y = a $\vee$ y = b''\par
3. Literals MUST always have a predicate name and entity, e.g. Rounded(x) or City(guilin)\par
4. ALWAYS put quantifiers and variables at the beginning of the FOL formula\par
5. Use only these variable sets: no variables; one variable x; two variables x,y; three variables x,y,z\par
6. AVOID long predicate names --- use short, clear names like Performs(x) not PerformsInSchoolTalentShowOften(x)\par
7. The FOL MUST accurately reflect the meaning of the NL statement
\end{promptbox}

\paragraph{P1, user message.}
\begin{promptbox}
Examples of correct NL $\rightarrow$ FOL translation:\par
NL: If someone is entire, then he is not serious, and vice versa.\\
FOL: \fol{$\exists$x Entire(x) $\leftrightarrow$ $\neg$Serious(x)}\par
NL: If there is at least one person who is both not excited and not timid, then Jonathan is elderly.\\
FOL: \fol{($\exists$x $\neg$Excited(x) $\wedge$ $\neg$Timid(x)) $\rightarrow$ Elderly(Jonathan)}\par
NL: Someone who is either not fresh or entire is always not serious.\\
FOL: \fol{$\forall$x ($\neg$Fresh(x) $\vee$ Entire(x)) $\rightarrow$ $\neg$Serious(x)}\par
NL: If Nathalie is not blue, then Collier is entire.\\
FOL: \fol{$\neg$Blue(Nathalie) $\rightarrow$ Entire(Collier)}\par
NL: Someone is courteous and not elderly if and only if he is not excited and not various.\\
FOL: \fol{$\exists$x (Courteous(x) $\wedge$ $\neg$Elderly(x)) $\leftrightarrow$ ($\neg$Excited(x) $\wedge$ $\neg$Various(x))}\par
Now translate the following argument. Follow the FOL notation rules exactly.\par
=== INPUT ===\\
PREMISES:\\
1. \fol{<premise 1>}\\
2. \fol{<premise 2>} \dots\par
CONCLUSION:\\
\fol{<conclusion>}\par
=== OUTPUT FORMAT ===\\
Respond using ONLY these four labeled sections:\par
ENTITIES: entity1, entity2, \dots\par
PREDICATES:\\
- PredicateName(x): short meaning\par
PREMISES\_FOL:\\
1. \fol{<FOL formula>}\\
2. \fol{<FOL formula>}\par
CONCLUSION\_FOL: \fol{<FOL formula>}
\end{promptbox}

\paragraph{P2, system message.}
\begin{promptbox}
You translate English arguments into first-order logic (FOL) so that a theorem prover can check them.\par
Conventions:\\
- Operators: $\neg$ (not), $\wedge$ (and), $\vee$ (inclusive or), $\oplus$ (exclusive or, for ``either \dots\ or \dots\ but not both''), $\rightarrow$ (if \dots\ then), $\leftrightarrow$ (if and only if), $\forall$ (for all), $\exists$ (there exists), = (identity).\\
- Predicates are capitalised CamelCase names with arguments: Dog(x), LivesIn(x, paris).\\
- Constants for named individuals are lowercase CamelCase with no spaces or punctuation: johnSmith, newYorkCity.\\
- Variables are x, y, z. Put parentheses around the whole scope of every quantifier: \fol{$\forall$x (Dog(x) $\rightarrow$ Animal(x))}.\\
- Use the same predicate name and constant for the same concept in every premise and in the conclusion.\\
- Translate the meaning, not the wording; do not add facts that the sentence does not state.\\
- Write each formula on a single line.
\end{promptbox}

\paragraph{P2, user message.}
\begin{promptbox}
Example:\par
PREMISES:\\
1. Every violinist in the orchestra practises daily.\\
2. Anyone who practises daily and has perfect pitch can play solos.\\
3. Either Mara is a violinist in the orchestra or she is a conductor, but not both.\\
4. Mara has perfect pitch.\\
5. No conductor plays solos.\par
CONCLUSION:\\
Mara can play solos.\par
ENTITIES: mara\par
PREDICATES:\\
- ViolinistIn(x, y): x is a violinist in orchestra y\\
- PractisesDaily(x): x practises daily\\
- PerfectPitch(x): x has perfect pitch\\
- CanPlaySolos(x): x can play solos\\
- Conductor(x): x is a conductor\par
PREMISES\_FOL:\\
1. \fol{$\forall$x (ViolinistIn(x, orchestra) $\rightarrow$ PractisesDaily(x))}\\
2. \fol{$\forall$x ((PractisesDaily(x) $\wedge$ PerfectPitch(x)) $\rightarrow$ CanPlaySolos(x))}\\
3. \fol{ViolinistIn(mara, orchestra) $\oplus$ Conductor(mara)}\\
4. \fol{PerfectPitch(mara)}\\
5. \fol{$\forall$x (Conductor(x) $\rightarrow$ $\neg$CanPlaySolos(x))}\par
CONCLUSION\_FOL: \fol{CanPlaySolos(mara)}\par
Now translate this argument in the same format.\par
PREMISES:\\
1. \fol{<premise 1>}\\
2. \fol{<premise 2>} \dots\par
CONCLUSION:\\
\fol{<conclusion>}\par
Answer with exactly these four sections and nothing else:\\
ENTITIES: \dots\par
PREDICATES:\\
- \dots\par
PREMISES\_FOL:\\
1. \dots\par
CONCLUSION\_FOL: \fol{<one FOL formula>}
\end{promptbox}

\section{Appendix B: Parsers and Checker}

\paragraph{Initial parser.} We use regular expressions to locate the ENTITIES, PREDICATES, PREMISES\_FOL, and CONCLUSION\_FOL sections. The parser splits the premises into numbered formulas and sends the extracted formulas to the checker without normalization.

\paragraph{Uniform parser.} Starting from the same raw output, we apply the following normalization steps in order to model and reference formulas, where applicable:
\begin{enumerate}
\setlength\itemsep{2pt}
\item Conclusion: the first non-empty line of the CONCLUSION\_FOL section, with list markers and Markdown emphasis removed.
\item Quotes and subscripts: curly quotes become straight quotes, quoted names become identifiers (\fol{"New York"} $\rightarrow$ \fol{New\_York}), and subscript digits become digits (\fol{x}$_1\rightarrow$\fol{x1}).
\item Trailing commentary: text after the formula is removed when it starts outside all parentheses with a comment marker (\fol{//}, \fol{[Note:}), a parenthesised remark, a connective word such as \emph{since}, \emph{however} or \emph{because}, or three plain words in a row. For example, \fol{$\forall$x Costs(x, z) $\rightarrow$ BelowUS300(z) [Note: This conclusion does not directly match premise 1 \dots]} becomes \fol{$\forall$x Costs(x, z) $\rightarrow$ BelowUS300(z)}.
\item Brackets: \fol{[ ]} used for grouping become \fol{( )}.
\item Argument names: an argument of a predicate or function that contains spaces or punctuation becomes one identifier, e.g.\ \fol{Stable(Diamond Mine)} $\rightarrow$ \fol{Stable(Diamond\_Mine)} and \fol{State(U.S.)} $\rightarrow$ \fol{State(U\_S)}.
\end{enumerate}
In the main FOLIO run, normalization removed commentary from 16 model formulas and joined 305 argument names in 198 model formulas. It did not change reference formulas.

\paragraph{Compilation to Prover9.} The checker tokenizes formulas and parses them with precedence $\leftrightarrow<\rightarrow<\oplus<\vee<\wedge<\neg$. It converts identifiers to ASCII and adds role-specific prefixes: \fol{P\_} for predicates, \fol{f\_} for functions, \fol{c\_} for constants, and \fol{v\_} for variables unless they already start with \fol{u}--\fol{z}. Equality is retained, and $a\oplus b$ becomes $(a\wedge\neg b)\vee(\neg a\wedge b)$. For original FOLIO and model outputs, widest scope extends a quantifier to the end of the formula unless parentheses close its scope. Thus $\forall x\,A(x)\rightarrow B(x)$ means $\forall x\,(A(x)\rightarrow B(x))$. For corrected references, narrow scope binds only the formula immediately following the quantifier. If unbalanced parentheses prevent parsing, we append missing closing parentheses, remove surplus closing parentheses from the end, or prepend opening parentheses. We retain the first repaired formula that parses.

\paragraph{Labels.} Prover9 attempts to prove the conclusion $C$ and then its negation $\neg C$, with 10 seconds for each proof. If $C$ is proved, the answer is True; if both are proved, the premises are also recorded as inconsistent. If only $\neg C$ is proved, the answer is False. If neither is proved, the answer is Uncertain. A parsing or prover input error returns Error. We do not add a unique-names assumption.

\section{Appendix C: Error Categories}

Table~\ref{tab:cats} defines the categories used for the 50 initially incorrect outputs and provides an example of each.

\begin{table}[htbp]
\centering
\small
\setlength{\tabcolsep}{5pt}
\begin{tabularx}{\linewidth}{@{}p{0.21\linewidth}rXX@{}}
\toprule
Category & $n$ & Definition & Example (model, FOLIO problem) \\
\midrule
Incorrect logical structure & 15 & Wrong quantifier, scope, negation, connective, or a free variable & ``taller than everyone in his class'' becomes \fol{$\forall$z Taller(Michael, z)}, and the premises become inconsistent (Llama-3.1-8B, 116) \\
\addlinespace[3pt]
Omitted premise content & 7 & A premise, or part of one, is dropped or merged away & \fol{Book(walden)} is missing from the premises (Llama-3.1-8B, 87) \\
\addlinespace[3pt]
Incorrect reference or ambiguous NL & 7 & The model's answer matches the corrected answer or a defensible reading of the text & The corrected release changes the answer to Uncertain, the model's answer (Gemma-3-27B, 40) \\
\addlinespace[3pt]
Non-FOL output & 6 & Still unparseable after the uniform parser & $\oplus$ applied to terms instead of formulas (Gemma-3-27B, 65) \\
\addlinespace[3pt]
Inclusive instead of exclusive disjunction & 5 & ``Either \dots\ or \dots'' written with $\vee$ where the answer needs $\oplus$ & ``either happy or sad'' written with $\vee$ (Llama-3.3-70B, 192) \\
\addlinespace[3pt]
Inconsistent identifiers & 4 & Premises and conclusion use different names for one concept, so they do not connect & The conclusion uses \fol{ArtificallySelected}, the premises \fol{FormOfArtificialSelection} (Qwen3-32B, 142) \\
\addlinespace[3pt]
Missing commonsense assumption & 3 & The answer needs a fact the text leaves implicit & Requires that bees are animals; the reference formulas fail here too (Llama-3.3-70B, 99) \\
\addlinespace[3pt]
Fact-to-rule rewriting & 2 & An individual or ground fact becomes a quantified rule & John's car becomes a predicate \fol{JohnsCar(x)} and the conclusion a rule (DeepSeek-V3, 123) \\
\addlinespace[3pt]
Normalizer artifact & 1 & An early normalizer version damaged a correct formula; fixed in the final parser & An argument containing ``Vienna Music Society'' was truncated (Llama-3.3-70B, 37) \\
\bottomrule
\end{tabularx}
\caption{Error categories for the 50 inspected outputs initially scored incorrect.}
\label{tab:cats}
\end{table}

\section{Appendix D: Additional Tables}

Table~\ref{tab:xor} reports accuracy when models retain or omit exclusive disjunction. Table~\ref{tab:auto} reports automatic error categories. Detectors run in the listed order, and each error is assigned to the first matching category.

\begin{table}[htbp]
\centering
\small
\setlength{\tabcolsep}{9pt}
\begin{tabular}{@{}lccc@{}}
\toprule
Model & Omitted & Acc.\ kept & Acc.\ omitted \\
\midrule
Llama-3.1-8B & 32 & 44 (32) & 47 (32) \\
Qwen2.5-7B & 44 & 45 (20) & 43 (44) \\
Gemma-3-27B & 25 & 74 (39) & 60 (25) \\
Mistral-Small-24B & 41 & 83 (23) & 56 (41) \\
Llama-3.3-70B & 58 & 67 (6) & 71 (58) \\
Qwen3-32B & 60 & 100 (4) & 67 (60) \\
DeepSeek-V3 & 39 & 80 (25) & 59 (39) \\
Qwen2.5-72B & 48 & 88 (16) & 75 (48) \\
\bottomrule
\end{tabular}
\caption{The 64 FOLIO problems whose reference uses $\oplus$: how many translations omit it, and accuracy (\%) when the model keeps or omits it (number of problems in parentheses).}
\label{tab:xor}
\end{table}

\begin{table}[htbp]
\centering
\small
\setlength{\tabcolsep}{7pt}
\begin{tabular}{@{}lrrrrrrr@{}}
\toprule
Model & Wrong & Unp. & F2R & Pred. & Arity & Const. & Other \\
\midrule
Llama-3.1-8B & 111 & 18 & 64 & 8 & 0 & 1 & 20 \\
Qwen2.5-7B & 95 & 15 & 5 & 17 & 1 & 11 & 46 \\
Gemma-3-27B & 68 & 12 & 0 & 5 & 0 & 3 & 48 \\
Mistral-Small-24B & 59 & 3 & 2 & 6 & 2 & 3 & 43 \\
Llama-3.3-70B & 57 & 9 & 4 & 3 & 0 & 2 & 39 \\
Qwen3-32B & 55 & 5 & 1 & 5 & 0 & 1 & 43 \\
DeepSeek-V3 & 48 & 4 & 5 & 2 & 0 & 1 & 36 \\
Qwen2.5-72B & 44 & 1 & 0 & 2 & 0 & 2 & 39 \\
\midrule
All & 537 & 67 & 81 & 48 & 3 & 24 & 314 \\
\bottomrule
\end{tabular}
\caption{Automatic categories for all incorrect answers (FOLIO, P1, seed 42). Unp.: still unparseable after the uniform parser. F2R: ground reference conclusion, quantified model conclusion. Pred.: the conclusion uses a predicate no premise uses. Arity: one predicate name used with two arities. Const.: the conclusion names an individual no premise names. On the inspected sample, Unp.\ matches the manual category in 6 of 6 cases and Const.\ in 0 of 5.}
\label{tab:auto}
\end{table}

\section{Appendix E: ProverQA Sample}

We use the ProverQA development split \citep{qi2025proverqa}, with 500 problems per difficulty level. We split the context into premise sentences paired with their reference formulas. The question provides the conclusion and its reference formula; labels A/B/C map to True/False/Uncertain. Of 1,500 problems, 1,458 have a reference formula for every context sentence, and our checker reproduces the expected answer for 1,443 of these. We sample 100 eligible problems per difficulty level using random seed 0. All ProverQA runs use P1, seed 42, and the uniform parser.

\end{document}